\pdfoutput=1
\documentclass[10pt,twocolumn,letterpaper]{article}

\usepackage[pagenumbers]{cvpr} % arXiv version

\usepackage{cuted} %< for strip environment

\usepackage{currfile} %< for \currfilebase macro

\usepackage{caption} %< for "\captionof" commands (teaser)
\usepackage{booktabs}
\usepackage{colortbl}
\definecolor{oursrow}{RGB}{232,241,252}
\usepackage{multirow}
\usepackage{xspace}
\usepackage{amsmath}
\usepackage{amssymb}

\definecolor{cvprblue}{rgb}{0.21,0.49,0.74}
\usepackage[breaklinks,colorlinks,allcolors=cvprblue]{hyperref}

\newcommand{\lvConfVbNineSZeroSuccessShare}{74.5}

\newcommand{\lvConfVbNineSTwoSuccessShare}{59.8}

\newcommand{\lvENineOSuccessShare}{98.5}

\newcommand{\lvENineVbSevenpSZeroSuccessShare}{91.0}

\newcommand{\lvENineVbNineSZeroSuccessShare}{91.5}

\newcommand{\lvENineVfNineSZeroSuccessShare}{74.0}

\newcommand{\lvENineVsZeroSZeroSuccessShare}{96.5}

\newcommand{\lvENineVsNineSZeroSuccessShare}{93.0}
\newcommand{\lvHOneEstimate}{+67.8}
\newcommand{\lvHOneHi}{+69.6}
\newcommand{\lvHOneLo}{+66.1}

\newcommand{\lvHTwoEstimate}{+67.7}
\newcommand{\lvHTwoHi}{+77.0}
\newcommand{\lvHTwoLo}{+58.3}

\newcommand{\lvHThreeEstimate}{+55.9}
\newcommand{\lvHThreeHi}{+65.5}
\newcommand{\lvHThreeLo}{+46.2}

\newcommand{\lvHFourEstimate}{+0.2}
\newcommand{\lvHFourHi}{+1.0}
\newcommand{\lvHFourLo}{-0.5}

\newcommand{\lvHFiveEstimate}{+55.6}
\newcommand{\lvHFiveHi}{+64.2}
\newcommand{\lvHFiveLo}{+47.0}

\newcommand{\lvHSixEstimate}{-17.4}
\newcommand{\lvHSixHi}{-10.2}
\newcommand{\lvHSixLo}{-24.5}

\newcommand{\lvHSevenEstimate}{-3.2}
\newcommand{\lvHSevenHi}{+19.4}
\newcommand{\lvHSevenLo}{-25.8}

\newcommand{\lvRecipeConfORouteReplayMean}{90.8}

\newcommand{\lvRecipeConfOSuccessMean}{0.0}

\newcommand{\lvRecipeConfVbSevenpRouteReplayMean}{27.5}

\newcommand{\lvRecipeConfVbSevenpStoppedBetweenMean}{13.8}

\newcommand{\lvRecipeConfVbSevenpSuccessHi}{17.9}
\newcommand{\lvRecipeConfVbSevenpSuccessLo}{6.1}
\newcommand{\lvRecipeConfVbSevenpSuccessMean}{12.0}

\newcommand{\lvRecipeConfVbNineOffspotMean}{61.6}

\newcommand{\lvRecipeConfVbNineRouteReplayMean}{10.8}

\newcommand{\lvRecipeConfVbNineSuccessHi}{75.8}
\newcommand{\lvRecipeConfVbNineSuccessLo}{59.9}
\newcommand{\lvRecipeConfVbNineSuccessMean}{67.8}

\newcommand{\lvRecipeConfVbNinenmRouteReplayMean}{8.8}

\newcommand{\lvRecipeConfVbNinenmSuccessHi}{81.0}
\newcommand{\lvRecipeConfVbNinenmSuccessLo}{40.3}
\newcommand{\lvRecipeConfVbNinenmSuccessMean}{60.7}

\newcommand{\lvRecipeConfVfNineRouteReplayMean}{30.5}

\newcommand{\lvRecipeConfVfNineSuccessHi}{30.9}
\newcommand{\lvRecipeConfVfNineSuccessLo}{26.2}
\newcommand{\lvRecipeConfVfNineSuccessMean}{28.6}

\newcommand{\lvRecipeConfVfNinecRouteReplayMean}{9.5}

\newcommand{\lvRecipeConfVfNinecSuccessLo}{1.9}
\newcommand{\lvRecipeConfVfNinecSuccessMean}{63.9}

\newcommand{\lvRecipeConfVsZeroRouteReplayMean}{95.7}

\newcommand{\lvRecipeConfVsZeroSuccessHi}{0.9}

\newcommand{\lvRecipeConfVsZeroSuccessMean}{0.2}

\newcommand{\lvRecipeConfVsNineRouteReplayMean}{90.8}

\newcommand{\lvRecipeConfVsNineSuccessHi}{1.0}

\newcommand{\lvRecipeConfVsNineSuccessMean}{0.4}

\newcommand{\lvSOneHi}{+11.8}
\newcommand{\lvSOneLo}{+2.9}

\newcommand{\lvWhVbNineRedirectFbShare}{77.6}

\newcommand{\lvWhVbNineRedirectLrShare}{85.1}

\newcommand{\lvWhVbNineRedirectShare}{81.2}

\newcommand{\lvWhVbNineTrueSuccessShare}{0.5}

\newcommand{\lvWhVbNinenmRedirectShare}{49.5}

\newcommand{\lvWhVfNinecRedirectShare}{66.8}

\newcommand{\lxCThreeAllReachK}{269}
\newcommand{\lxCThreeFrontOfAllReachPct}{96}
\newcommand{\lxCThreeFrontReachK}{259}
\newcommand{\lxCThreeFrontReachN}{800}

\newcommand{\lxCThreeOtherReachSuccK}{1{,}190}
\newcommand{\lxCThreeOtherReachSuccN}{1{,}200}
\newcommand{\lxCThreeOtherReachSuccShare}{99.2}
\newcommand{\lxCThreePermP}{0.005}

\newcommand{\lxHFourEstimateAbs}{0.2}

\newcommand{\lxHThreeEstimateAbs}{55.9}
\newcommand{\lxHlOneDiff}{+8.5}
\newcommand{\lxHlOneDiffAbs}{8.5}
\newcommand{\lxHlOneHi}{+12.4}
\newcommand{\lxHlOneLo}{+4.7}

\newcommand{\lxHlTwoEstimateAbs}{55.0}
\newcommand{\lxHlTwoHi}{+61.2}
\newcommand{\lxHlTwoLo}{+48.8}

\newcommand{\lxHpOneDiffAbs}{63.5}

\newcommand{\lxHpTwoDiff}{-1.5}

\newcommand{\lxHpTwoHi}{+1.6}
\newcommand{\lxHpTwoLo}{-4.9}

\newcommand{\lxMotionApproaches}{414}
\newcommand{\lxMotionCarries}{220}
\newcommand{\lxMotionDropped}{152}
\newcommand{\lxMotionDroppedGround}{60}
\newcommand{\lxMotionDroppedHeight}{80}
\newcommand{\lxMotionRecordedMin}{18.3}
\newcommand{\lxMotionRecordedMinInt}{18}
\newcommand{\lxMotionRobotMinInt}{81}
\newcommand{\lxMotionSegments}{634}
\newcommand{\lxMotionSessions}{70}
\newcommand{\lxMotionShareApproach}{19}
\newcommand{\lxMotionShareCarry}{11}
\newcommand{\lxMotionShareHuman}{70}
\newcommand{\lxMotionShareMotion}{30}

\newcommand{\lxOHarnessShare}{78.2}
\newcommand{\lxPlBNineConfFrontK}{99}
\newcommand{\lxPlBNineConfFrontN}{160}

\newcommand{\lxPlBNineConfHi}{86.6}
\newcommand{\lxPlBNineConfK}{333}
\newcommand{\lxPlBNineConfLo}{79.3}

\newcommand{\lxPlBNineConfOtherK}{234}
\newcommand{\lxPlBNineConfOtherN}{240}
\newcommand{\lxPlBNineConfOtherShare}{97.5}
\newcommand{\lxPlBNineConfShare}{83.2}
\newcommand{\lxPlBNineConfTasksSolved}{10}

\newcommand{\lxPlBNineHarnessShare}{93.8}

\newcommand{\lxPlBNineIndomainShare}{97.0}

\newcommand{\lxPlSZeroConfK}{79}

\newcommand{\lxPlSZeroConfN}{400}

\newcommand{\lxPlSZeroConfShare}{19.8}

\newcommand{\lxPlSZeroConfTasksZero}{7}

\newcommand{\lxPlSZeroHarnessShare}{85.2}

\newcommand{\lxPlSZeroIndomainShare}{98.5}

\newcommand{\lxRealHarnessHeightMax}{11.8}
\newcommand{\lxRealHarnessHeightMin}{7.8}

\newcommand{\lxRealLocEtoeHi}{36.0}
\newcommand{\lxRealLocEtoeK}{3}
\newcommand{\lxRealLocEtoeLo}{5.2}
\newcommand{\lxRealLocEtoeN}{20}
\newcommand{\lxRealLocEtoeShare}{15.0}

\newcommand{\lxRealLocHarnessHi}{61.3}
\newcommand{\lxRealLocHarnessK}{8}
\newcommand{\lxRealLocHarnessLo}{21.9}
\newcommand{\lxRealLocHarnessN}{20}
\newcommand{\lxRealLocHarnessShare}{40.0}
\newcommand{\lxRealLocHarnessStep}{3{,}000}
\newcommand{\lxRealOffEtoeHi}{16.1}
\newcommand{\lxRealOffEtoeK}{0}
\newcommand{\lxRealOffEtoeLo}{0.0}
\newcommand{\lxRealOffEtoeN}{20}

\newcommand{\lxRealOffHarnessHi}{16.1}
\newcommand{\lxRealOffHarnessK}{0}
\newcommand{\lxRealOffHarnessLo}{0.0}
\newcommand{\lxRealOffHarnessN}{20}
\newcommand{\lxRealOffHarnessShare}{0.0}
\newcommand{\lxRealOffHarnessStep}{1{,}000}
\newcommand{\lxRealPlaceDistMax}{4.9}
\newcommand{\lxRobustPosTasks}{10}
\newcommand{\lxRobustSignP}{0.002}

\newcommand{\lxRtPlBEtoeInShare}{47.0}

\newcommand{\lxRtPlBEtoeSwapShare}{6.6}

\newcommand{\lxRtPlBTposeInShare}{77.4}

\newcommand{\lxRtPlBTposeSwapShare}{29.8}

\newcommand{\lxRtPlSEtoeInShare}{35.0}

\newcommand{\lxRtPlSEtoeSwapN}{199}
\newcommand{\lxRtPlSEtoeSwapShare}{0.0}

\newcommand{\lxRtPlSTposeSwapShare}{5.5}

\newcommand{\lxRtSvBEtoeInShare}{34.2}
\newcommand{\lxRtSvBEtoeSwapK}{2}
\newcommand{\lxRtSvBEtoeSwapN}{196}
\newcommand{\lxRtSvBEtoeSwapShare}{1.0}

\newcommand{\lxRtSvBTposeInShare}{59.5}

\newcommand{\lxRtSvBTposeSwapShare}{10.1}

\newcommand{\lxRtSvSEtoeInShare}{62.0}

\newcommand{\lxRtSvSEtoeSwapN}{199}
\newcommand{\lxRtSvSEtoeSwapShare}{0.0}

\newcommand{\lxRtSvSTposeInShare}{61.8}

\newcommand{\lxRtSvSTposeSwapShare}{1.5}
\newcommand{\lxSOneOMinusVbNineAbs}{7.0}

\newcommand{\lxVaBNineConfFrontK}{5}
\newcommand{\lxVaBNineConfFrontN}{160}
\newcommand{\lxVaBNineConfHi}{53.4}

\newcommand{\lxVaBNineConfLo}{43.6}

\newcommand{\lxVaBNineConfShare}{48.5}

\newcommand{\lxVaBNineHarnessShare}{74.2}

\newcommand{\lxVaBNineIndomainShare}{91.0}

\newcommand{\lxVaHOneDiffAbs}{48.5}

\newcommand{\lxVaOConfShare}{0.0}
\newcommand{\lxVaOConfSwitched}{351}
\newcommand{\lxVaOConfSwitchedShare}{87.8}

\newcommand{\lxVaOHarnessShare}{54.8}

\newcommand{\lxVaOIndomainShare}{99.0}

\newcommand{\lxVbNineHarnessShare}{93.5}

\newcommand{\lxVbNinenmMinusVfNineAbs}{32.1}
\newcommand{\lxVbNinenmMinusVfNineHi}{+45.3}
\newcommand{\lxVbNinenmMinusVfNineLo}{+18.9}

\newcommand{\lxVbSevenpHarnessShare}{85.5}
\newcommand{\lxWfVbNineFbAgainst}{2.9}
\newcommand{\lxWfVbNineFbWith}{82.4}

\newcommand{\lxWfVbNineLrWith}{81.1}
\newcommand{\lxWfVbSevenpFbAgainst}{15.3}
\newcommand{\lxWfVbSevenpFbWith}{64.3}

\newcommand{\lxWfVbSevenpLrWith}{68.9}
\newcommand{\lxXhFourDiff}{+19.5}
\newcommand{\lxXhFourDiffAbs}{19.5}
\newcommand{\lxXhFourHi}{+24.9}
\newcommand{\lxXhFourLo}{+13.9}

\newcommand{\lxXhOneDiffAbs}{8.0}
\newcommand{\lxXhOneHi}{+11.9}
\newcommand{\lxXhOneLo}{+4.2}

\newcommand{\lxXhThreeDiffAbs}{7.3}
\newcommand{\lxXhThreeHi}{+11.9}
\newcommand{\lxXhThreeLo}{+2.6}

\newcommand{\lxXhTwoEstimateAbs}{53.2}

\newcommand{\lxXhTwoEtoeDiffAbs}{61.3}

\newcommand{\lxXhTwoHi}{+59.7}
\newcommand{\lxXhTwoLo}{+46.8}



\newcommand{\rel}{Rel.\xspace}
\newcommand{\rS}{S\xspace}
\newcommand{\rSM}{S+M\xspace}
\newcommand{\rL}{L\xspace}
\newcommand{\rLM}{L+M\xspace}
\newcommand{\pp}{\,pp\xspace}
\newcommand{\ci}[2]{[\mbox{#1},\,\mbox{#2}]}
\newcommand{\suppsec}[1]{App.~\ref{#1}}

\newcommand{\supptab}[1]{App.\ Tab.~\ref{#1}}

\title{A Few Minutes of Robot Motion Make Location Words Usable for a VLA}

\author{
Zhengcheng Shen \quad Florian Fleckner \quad Volodymyr Shcherbyna\\
Jiaming Wang \quad Jens Lambrecht \quad Linh K\"astner
}

\begin{document}
\maketitle
\begin{strip}
\centering
\includegraphics[width=\linewidth]{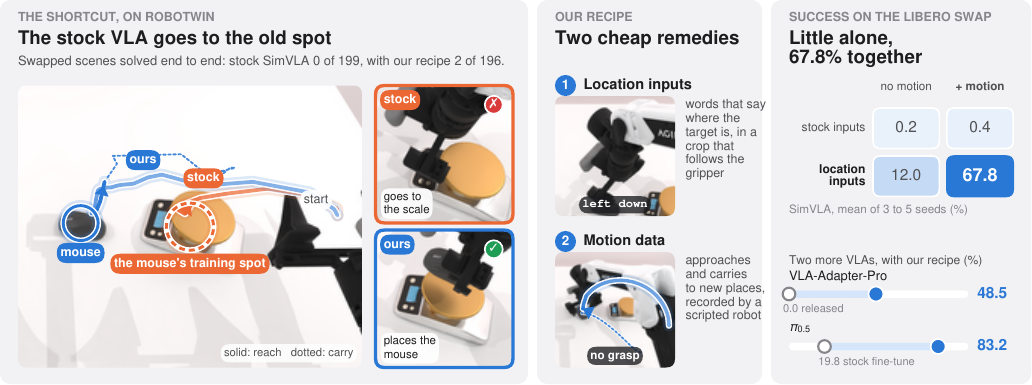}
\captionsetup{hypcap=false}
\captionof{figure}{\textbf{Location shortcut and synergistic repair.}
\emph{Left:} Re-rendered gripper trajectories (solid reach, dotted carry) on a swapped RoboTwin~2.0~\cite{robotwin2} scene (\suppsec{sec:robotwin}) where the mouse and scale trade positions.
Stock SimVLA~\cite{simvla} (orange) drives to the mouse's training spot, whereas SimVLA with our recipe (blue) picks the mouse and places it on the scale (one of \lxRtSvBEtoeSwapK{} swapped RoboTwin scenes of \lxRtSvBEtoeSwapN{} solved end to end).
\emph{Middle:} Ego-centric direction words in a gripper-anchored 30\,cm crop paired with scripted, contact-free motion data.
\emph{Right:} Mean swap success across 400 test episodes of LIBERO-Object~\cite{libero}: each remedy fails on its own (\lvRecipeConfVsNineSuccessMean\% and \lvRecipeConfVbSevenpSuccessMean\%), yet combining them reaches \lvRecipeConfVbNineSuccessMean\% on SimVLA and transfers to VLA-Adapter-Pro~\cite{vlaadapter} (\lxVaBNineConfShare\%) and $\pi_{0.5}$~\cite{pi05} (\lxPlBNineConfShare\%).}
\captionsetup{hypcap=true}
\label{fig:hero}
\end{strip}

\begin{abstract}
Vision-language-action (VLA) policies fine-tuned on LIBERO-Object clear nearly every benchmark episode, yet each target item starts at almost the same table coordinate across its demonstrations, so a policy can memorize where to go without locating what to pick.
When object positions swap, the released SimVLA and VLA-Adapter-Pro solve none of 400 test episodes, and SimVLA drives back to the target's training spot in \lvRecipeConfORouteReplayMean\% of trials (\emph{route replay}).
We address this shortcut without new human demonstrations by pairing two low-cost remedies.
First, our location inputs give the policy gripper-relative direction words, which SAM~2 and depth compute from a single operator mark drawn at the beginning of the task, together with a camera crop that moves with the gripper to hide global table coordinates.
Second, a scripted robot records \lxMotionRecordedMinInt{} minutes of contact-free approaches and carries with no grasps.
Neither remedy works alone.
On SimVLA, motion data alone reach \lvRecipeConfVsNineSuccessMean\% swap success and location inputs reach \lvRecipeConfVbSevenpSuccessMean\%, whereas combining them reaches \lvRecipeConfVbNineSuccessMean\% (and pointing the words at a distractor redirects the hand in \lvWhVbNineRedirectShare\% of trials).
When a motion planner brings the hand within 6\,cm of the target, untouched SimVLA already grasps \lxOHarnessShare\% (so the shortcut sits mainly in the reach), while our recipe further raises near-target grasping to \lxVbNineHarnessShare\%.
Applied without new human grasps, the combined recipe lifts VLA-Adapter-Pro to \lxVaBNineConfShare\% and fine-tuned $\pi_{0.5}$ to \lxPlBNineConfShare\% on the swap (\lxPlBNineIndomainShare\% in domain on $\pi_{0.5}$), and location inputs lift physical hover grasping from \lxRealOffHarnessShare\% to \lxRealLocHarnessShare\% on a Franka arm.
\end{abstract}

\section{Introduction}
\label{sec:intro}

Vision-language-action (VLA) policies map camera images and language instructions directly to robot control~\cite{rt2,openvla,pi0}, clearing almost every episode of the LIBERO-Object benchmark~\cite{libero,openvlaoft,vlaadapter,simvla}.
Every task has 50 demonstrations.
Across all 50, the target item starts at nearly the same table coordinate, so a policy can recall a fixed trajectory from the object's name without visual search~\cite{liberopro,liberoplus}.
When object positions swap across 400 test episodes (\cref{fig:hero}, left), the released SimVLA~\cite{simvla} and VLA-Adapter-Pro~\cite{vlaadapter} drop from \lvENineOSuccessShare\% and \lxVaOIndomainShare\% in domain to \lvRecipeConfOSuccessMean\% and \lxVaOConfShare\%, with SimVLA driving straight to the target's training spot in \lvRecipeConfORouteReplayMean\% of trials (\emph{route replay}), and stock fine-tuned $\pi_{0.5}$~\cite{pi05} drops from \lxPlSZeroIndomainShare\% to \lxPlSZeroConfShare\% (and \lxRtSvSEtoeSwapShare\% on RoboTwin~2.0~\cite{robotwin2}, \suppsec{sec:robotwin}).

\begin{figure*}[t]
\centering
\includegraphics[width=\linewidth]{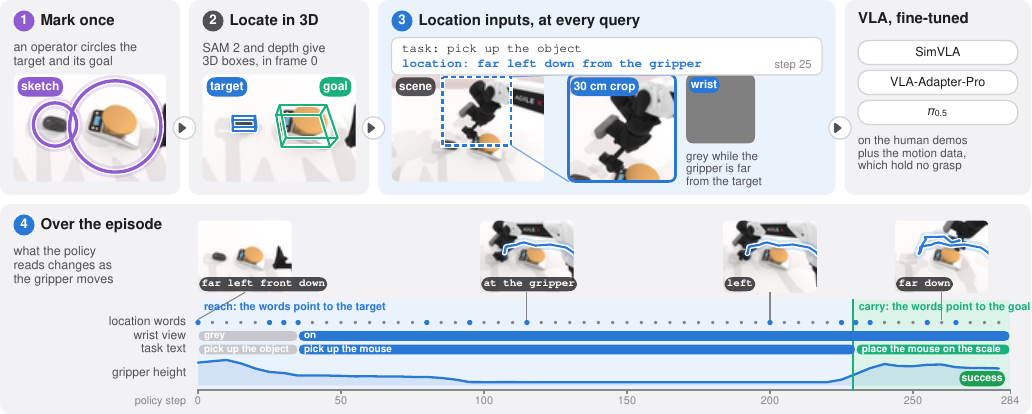}
\caption{\textbf{Method overview on the RoboTwin~2.0 scene of \cref{fig:hero}.}
(1)~In frame~0, a simulated operator circles the target and its goal (or draws an arrow to the basket on LIBERO-Object).
(2)~SAM~2~\cite{sam2} and calibrated depth convert both marks into fixed 3D boxes $B_0$.
(3)~At each query $t$, the policy receives a task prompt, relative direction words $w_t$, a 30\,cm scene crop $\mathcal{C}_{w}(I_t, p_t)$ moving with the gripper (dashed box, enlarged), and a gated wrist view, and is fine-tuned on human demonstrations mixed with grasp-free motion.
(4)~Closed-loop timeline over policy steps: blue dots mark updates to $w_t$ that switch from the target to the goal after the pick and keep the wrist view grey until the gripper first enters 10\,cm.}
\label{fig:pipeline}
\end{figure*}

Collecting new teleoperated demonstrations across the table is costly.
Two cheap remedies avoid new grasps (\cref{fig:pipeline}).
First, \emph{location inputs} (\rL) locate the target once at the start of the task via an operator mark, SAM~2~\cite{sam2}, and depth, feeding the policy live gripper-relative direction words inside a camera crop that moves with the gripper to hide global table coordinates.
Second, a scripted controller records \lxMotionRecordedMinInt{} minutes of contact-free approaches and carries (\emph{motion data}, +M) with no grasps or releases, so every grasp seen during training comes from the original human demonstrations.

A 2$\times$2 multi-seed study on SimVLA shows that neither remedy works alone (\cref{fig:analysis}a).
Both fail in isolation.
Motion data under stock inputs (\rSM) reach \lvRecipeConfVsNineSuccessMean\% swap success and location inputs on the demonstrations alone (\rL) reach \lvRecipeConfVbSevenpSuccessMean\%, whereas combining them (\rLM) jumps to \lvRecipeConfVbNineSuccessMean\% (\lvHFiveEstimate\pp{} interaction) and improves all \lxRobustPosTasks{} tasks.
Aiming the direction words at a distractor redirects \rLM to lift that distractor first in \lvWhVbNineRedirectShare\% of episodes (\cref{fig:analysis}d), while visual-frame ablations confirm that moving the coordinate frame with the gripper closes the pixel shortcut (\cref{sec:frame}).

Evaluating policies inside a reach-planning harness (\cref{fig:harness}) reveals both where the shortcut sits and a second gain from our recipe.
Bringing the hand within 6\,cm of the target lifts the untouched SimVLA from \lvRecipeConfOSuccessMean\% to \lxOHarnessShare\%, placing the main bottleneck in the reach.
Inside the harness, \rLM also boosts near-target grasp success across every model, rising from \lxOHarnessShare\% to \lxVbNineHarnessShare\% on SimVLA, from \lxVaOHarnessShare\% to \lxVaBNineHarnessShare\% (\lxXhFourDiff\pp) on VLA-Adapter-Pro, and from \lxPlSZeroHarnessShare\% to \lxPlBNineHarnessShare\% (\lxHlOneDiff\pp) on $\pi_{0.5}$.
End to end, \rLM lifts VLA-Adapter-Pro to \lxVaBNineConfShare\% and $\pi_{0.5}$ to \lxPlBNineConfShare\% on the swap, and location inputs raise physical hover grasping from \lxRealOffHarnessShare\% to \lxRealLocHarnessShare\% (\lxRealLocHarnessK/\lxRealLocHarnessN) on a Franka Panda (\cref{fig:real}).
Our contributions are:
\begin{itemize}
\item Quantifying the location shortcut across SimVLA, VLA-Adapter-Pro, and $\pi_{0.5}$ on LIBERO-Object and RoboTwin~2.0, with route replay as its primary signature.
\item A controlled 2$\times$2 multi-seed study showing that location inputs (\lvRecipeConfVbSevenpSuccessMean\%) and \lxMotionRecordedMinInt{} minutes of grasp-free motion (\lvRecipeConfVsNineSuccessMean\%) fail alone yet reach \lvRecipeConfVbNineSuccessMean\% together on SimVLA.
\item Stage-wise, counterfactual wrong-word (\lvWhVbNineRedirectShare\% redirection), and moving-frame analyses establishing causal text steering.
\item Reach-harness evaluations demonstrating both reach localization and higher in-harness grasp rates across all three VLAs, alongside end-to-end transfers to VLA-Adapter-Pro and $\pi_{0.5}$ and physical Franka validation.
\end{itemize}

\section{Related Work}
\label{sec:related}

\paragraph{Generalization of VLA policies.}
VLA policies fine-tune vision-language backbones on robot demonstrations~\cite{rt2,openvla,octo,pi0,pi05}, and compact architectures such as SimVLA~\cite{simvla} and VLA-Adapter~\cite{vlaadapter} match top LIBERO scores at lower compute.
Standard evaluations overstate their generalization.
THE COLOSSEUM~\cite{colosseum} varies lighting, distractors, and camera pose, LIBERO-Plus~\cite{liberoplus} perturbs seven environmental axes to uncover widespread instruction neglect, and LIBERO-PRO~\cite{liberopro} relocates initial object positions to reveal near-zero success on models that saturate the original suite.
Building on LIBERO-PRO's position perturbations, we trace these drops to the fixed start-spot coupling in the demonstrations and test a repair that requires no new human grasps.
Related closed-loop robotics benchmarks and generative simulation suites also evaluate embodied policies under dynamic layouts and language-grounded scenes~\cite{kastner2021arenarosnav,shcherbyna2025arena4,shcherbyna2025arenabench2,nguyen2026grove,nguyen2026peds,do2026d3dgen}, alongside broader efforts toward continual self-improvement in agentic robotics~\cite{wang2026agentic}.

\paragraph{Shortcuts in imitation learning.}
Deep networks latch onto cues that solve the training distribution without capturing task structure~\cite{geirhos2020shortcut}.
In behavioral cloning, conditioning on correlates of expert actions breeds causal confusion and copycat policies~\cite{dehaan2019causal,wen2020copycat}.
Fixed per-object start spots in LIBERO-Object turn each object name into a table-coordinate lookup that drives the arm back to the demonstration spot at test time.

\paragraph{Spatial conditioning for manipulation.}
Visual prompts can specify spatial targets.
RT-Trajectory~\cite{rttrajectory} and RT-Sketch~\cite{rtsketch} condition on 2D trajectories or goal sketches, MOKA~\cite{moka}, RoboPoint~\cite{robopoint}, and HAMSTER~\cite{hamster} predict points or paths with vision-language models, and TraceVLA~\cite{tracevla} and CrayonRobo~\cite{crayonrobo} draw prompts onto input frames.
Our approach passes gripper-relative direction words to the text encoder and shows that spatial cues alone achieve \lvRecipeConfVbSevenpSuccessMean\% on single-spot demonstrations until paired with workspace motion.
Beyond tabletop manipulation, spatial grounding and waypoint or semantic-memory guidance also underpin mobile robot navigation~\cite{kastner2021waypoint,kastner2021obstacleaware,kastner2021memory,kastner2022humanfollowing,kastner2022safety,kastner2023hybrid}, spatial imagination~\cite{shen2021spatialimagination,shen2022imagination}, and dynamic 3D localization~\cite{shen2023neuralslam,shen2023habitatdyn,shen2024odometryless}.

\paragraph{Ego-centric views and autonomous data.}
Wrist cameras generalize across spatial shifts better than fixed third-person views~\cite{hsu2022seehands} and motivate our gripper-centered crop and moving-frame ablations.
Cheaper teleoperated play~\cite{lynch2019play}, noise-injected or view-synthesized corrective labels~\cite{laskey2017dart,zhou2023nerfpalm}, generative visual augmentation~\cite{genaug}, and automatic demonstration synthesis~\cite{mimicgen} all broaden state coverage, yet each still relies on full contact-rich manipulation trajectories, whereas we test whether scripted free-space approaches and carries containing zero contact grasps suffice to repair both reaching and near-target grasping.

\section{Method}
\label{sec:method}

A VLA trained on single-spot demonstrations fails on swapped scenes for two reasons: its inputs reveal where the arm sits on the table, and its demonstrations never traverse other parts of the workspace.
Our recipe fixes both without new human demonstrations or a test-time motion planner (\cref{fig:pipeline}) by pairing ego-centric \emph{location inputs} (\rL) with scripted, \emph{grasp-free motion data} (+M).

\subsection{Problem Formulation and Location Inputs}
\label{sec:inputs}

At control step $t$, a stock VLA policy $\pi_\theta(a_t \mid I_t, I^{\text{wrist}}_t, s_t, \ell)$ reads a static third-person image $I_t$, a wrist image $I^{\text{wrist}}_t$, robot state $s_t = (p_t, r_t, g_t)$ (3D gripper position $p_t = (x_t, y_t, z_t)$, orientation $r_t$, and finger width $g_t$), and a task instruction $\ell$, then outputs an action chunk $a_t$.
When every demonstration for object $\ell$ starts at the same table spot, the policy can recall a fixed trajectory from three global shortcuts: static table pixels in $I_t$, object identity in $(\ell, I^{\text{wrist}}_t)$ seen from afar, or horizontal table coordinates $(x_t, y_t)$ in $s_t$.
Location inputs (\rL) block all three shortcuts and replace them with live direction words relative to the gripper (\cref{tab:channels}).

\begin{table}[t]
\centering
\scriptsize
\setlength{\tabcolsep}{0pt}
\begin{tabular*}{\columnwidth}{@{\extracolsep{\fill}}lll@{}}
\toprule
Channel & Stock shortcut path & Location-input intervention (\rL) \\
\midrule
Scene view & Static table pixels & 30\,cm crop $\mathcal{C}_w(I_t, p_t)$ on gripper \\
Name \& wrist & Recall spot from afar & Masked while $d_{\text{box}}(p_t, B_0) > 10$\,cm \\
Robot state & Global $(x_t, y_t)$ pose & Fix $(\bar{x}, \bar{y})$, keep $z_t, r_t, g_t$ \\
Target cue & Implicit in task name & Direction words $w_t$ from 3D box $B_0$ \\
\bottomrule
\end{tabular*}
\caption{\textbf{Closing global coordinate channels while adding relative direction.} Each component of \rL removes an absolute-position cue or supplies gripper-relative target direction.}
\label{tab:channels}
\end{table}

\paragraph{Locate once at task start.}
To separate finding the object from moving the arm, a simulated operator marks frame~0 once per episode by circling the target and drawing an arrow to the basket from first-frame masks.
SAM~2~\cite{sam2} and calibrated depth lift both marks into fixed 3D bounding boxes $B_0 = [b^{\min}, b^{\max}] \subset \mathbb{R}^3$ with center $c_0$.
No simulator state enters afterward, as verified by static and runtime code checks (\suppsec{sec:disclosure}).
Off-the-shelf detectors miss cluttered targets.
Across 500 swap start frames, open-vocabulary OWLv2~\cite{owlv2} placed both target and basket within 3\,cm on only 190 frames, whereas SAM~2 succeeded on 493.

\paragraph{Emit gripper-relative direction words.}
At step $t$, the active box $B_0$ tracks the target during the reach and switches to the basket once robot state detects a completed pick (a closed gripper command, finger width $g_t$ holding an object, and a 5\,cm rise in height $z_t$).
Let $c^*_0$ be $c_0$ during the reach and a release point above the basket during the carry, with offset $\Delta_t = c^*_0 - p_t$ and point-to-box distance
\begin{equation}
d_{\text{box}}(p_t, B_0) = \|\max(0,\, b^{\min} - p_t,\, p_t - b^{\max})\|_2.
\label{eq:boxgap}
\end{equation}
Each axis in $\{y, x, z\}$ with $|\Delta_t| \ge 2$\,cm during the reach adds a direction word (\texttt{left}/\texttt{right}, \texttt{front}/\texttt{back}, \texttt{down}/\texttt{up}) to a second prompt line $w_t$.
Beyond 10\,cm ($d_{\text{box}}(p_t, B_0) > 10$\,cm), $w_t$ adds \texttt{far} (such as \texttt{location: far left front down from the gripper}), and within 2\,cm on all axes it reads \texttt{at the gripper} or \texttt{at the basket} (\cref{fig:pipeline}, bottom).

\paragraph{Hide global coordinates and gate far-range vision.}
We replace $I_t$ with a square crop $\mathcal{C}_w(I_t, p_t)$ of physical width $w = 30$\,cm at the gripper's depth, projected through the calibrated camera matrix so the gripper stays horizontally centered and a quarter of the crop height below the top edge, and we hold horizontal state coordinates fixed at constants $(\bar{x}, \bar{y})$:
\begin{equation}
\tilde{I}_t = \mathcal{C}_w(I_t, p_t), \qquad \bar{s}_t = (\bar{x}, \bar{y}, z_t, r_t, g_t).
\label{eq:crop}
\end{equation}
Global table coordinates never enter.
While $d_{\text{box}}(p_t, B_0) > 10$\,cm before first entering that radius in each phase, the wrist view $I^{\text{wrist}}_t$ is set to uniform grey and the prompt reads \texttt{pick up the object} so far-range object recognition cannot trigger a memorized route.
This creates a simple two-stage loop: far from $B_0$, the policy follows the direction words $w_t$ across the table, and once inside 10\,cm, the target enters both the 30\,cm crop and the unmasked wrist view so local geometry guides the grasp (\cref{sec:frame} ablates both).
Training mirrors images, direction words $w_t$, state $\bar{s}_t$, and actions $a_t$ left-to-right with probability 0.5.

\subsection{Autonomous Grasp-Free Motion Data}
\label{sec:motion}

Demonstrations visit only two spots.
Even with direction words, a policy trained solely on those paths has never practiced moving across the rest of the table.
To supply workspace motion without human teleoperation, a scripted controller records contact-free segments $\mathcal{D}_{\text{motion}}$ on randomized layouts of the ten scenes, placing every object at least 7\,cm from all swap test positions of its task target and their left-right mirrors so training spots never overlap test spots.

Only free-space motion is saved: open-gripper \emph{approaches} from the start pose to a hover point within 3\,cm horizontally of an object, and lifted \emph{carries} starting 5\,cm above the table and ending before basket release.
Between segments, the script grasps, lifts, releases, and resets objects to rearrange the scene.
None of those transitions are saved.
Across \lxMotionSessions{} sessions, the robot recorded \lxMotionApproaches{} approaches and \lxMotionCarries{} carries totaling \lxMotionRecordedMin{} minutes of saved motion (\lxMotionRobotMinInt{} wall-clock minutes including unrecorded resets), after automated filters removed \lxMotionDropped{} of \lxMotionSegments{} segments (\lxMotionDroppedGround{} with grounding offsets and \lxMotionDroppedHeight{} low approaches).

\subsection{Joint Fine-Tuning}
\label{sec:training}

Starting from the released VLA checkpoint, fine-tuning minimizes the imitation loss $\mathcal{L}_{\text{VLA}}(\theta)$ on the mixture
\begin{equation}
\mathcal{D}_{\text{mix}} = (1 - \alpha)\,\mathcal{D}_{\text{demo}} + \alpha\,\mathcal{D}_{\text{motion}},
\label{eq:mix}
\end{equation}
with $\alpha = 0.30$ (\lxMotionShareHuman\% human demonstrations and \lxMotionShareMotion\% grasp-free motion: \lxMotionShareApproach\% approaches and \lxMotionShareCarry\% carries) and $\alpha = 0$ for demonstration-only baselines.
Every seed trains once.
All SimVLA runs train for 11{,}430 steps at batch size 32, and we evaluate the final checkpoint without checkpoint selection.

\section{Experiments}
\label{sec:experiments}
\label{sec:results}

\subsection{Experimental Setup and Study Design}
\label{sec:setup}
\label{sec:design}

LIBERO-Object~\cite{libero} comprises ten pick-and-place tasks of the form ``pick up the ketchup and place it in the basket'', each with 50 human demonstrations.
Across all 500 demonstrations, targets start at only two table coordinates (\emph{training spots}), five classes per spot.
We evaluate spatial generalization on the position-swap benchmark released by~\cite{anonharness} following LIBERO-PRO~\cite{liberopro}, in which every target starts at least 15\,cm from its own training spot while a distractor occupies that spot.
Seven targets stand more than 3\,cm from both training spots (\emph{off-spot}), and three occupy the other five classes' spot.
Each task uses one swap layout.
Within each task, 50 jittered initial states vary target coordinates by at most 2.3\,cm: states 0--9 (100 episodes) form the validation split, states 10--49 (400 held-out test episodes per checkpoint across the ten layouts, \suppsec{sec:pertask}) form the swap test split, and states 0--19 of original LIBERO-Object (200 episodes) measure in-domain retention.

An episode succeeds when LIBERO's goal predicate for the true target holds within 280 control steps (queried every 5 steps).
Post-hoc simulator traces, which never enter any policy, classify each failed episode by its first failing stage: \emph{route replay} grasps or first descends within 6\,cm of the target's demonstration grasp spot while staying over 4.5\,cm from the displaced target, \emph{other reach failures} stall between spots, drift elsewhere, or never descend, and later stages record failed grasps, carries, or basket releases.

To separate the effect of location inputs from that of motion data, we cross both remedies in a 2$\times$2 factorial design on SimVLA (\cref{tab:recipes}).
Stock-input recipes keep SimVLA's full-scene image, live wrist view, task prompt, and global state with $\alpha = 0$ (\rS) or $\alpha = 0.30$ (\rSM), whereas location-input recipes apply \cref{sec:inputs} with $\alpha = 0$ (\rL) or $\alpha = 0.30$ (\rLM, ours), compared against the untouched released checkpoint (\rel).\footnote{Released SimVLA checkpoint (step 150{,}000): Hugging Face \texttt{YuankaiLuo/\allowbreak SimVLA-LIBERO}.}
Three single-factor ablations of \rLM probe visual framing (\cref{sec:frame}) by disabling mirroring (\emph{no mirroring}) and, with mirroring off, replacing the $w = 30$\,cm crop with a $w = 1.6$\,m gripper-centered crop that keeps the entire workspace visible in every training frame while moving with the gripper, or with the static full-scene camera.
Every seed is reported.
Each recipe trains from 3--5 independent random seeds (2 seeds for the 1.6\,m crop), with multi-seed recipe means carrying 95\% $t$ confidence intervals and single-checkpoint episode rates carrying 95\% Wilson intervals~\cite{wilson1927probable}.
Two-sided pooled-variance $t$ tests compare multi-seed recipe means, task-stratified Mantel-Haenszel tests~\cite{mantel1959statistical} compare pooled episode rates, and exact McNemar tests~\cite{mcnemar1947note} with Newcombe intervals~\cite{newcombe1998paired} compare paired single-checkpoint runs.

\begin{table}[t]
\centering
\small
\setlength{\tabcolsep}{0pt}
\begin{tabular*}{\columnwidth}{@{\extracolsep{\fill}}lccrrr@{}}
\toprule
Recipe & Seeds & \multicolumn{2}{c}{Swap success (\%)} & Route & In \\
\cmidrule(lr){3-4}
 & & mean & 95\% CI & replay & domain \\
\midrule
\rel (released) & -- & \lvRecipeConfOSuccessMean{} & -- & \lvRecipeConfORouteReplayMean{} & \lvENineOSuccessShare{} \\
\rS & 3 & \lvRecipeConfVsZeroSuccessMean{} & \ci{0.0}{\lvRecipeConfVsZeroSuccessHi}$^*$ & \lvRecipeConfVsZeroRouteReplayMean{} & \lvENineVsZeroSZeroSuccessShare{} \\
\rSM & 5 & \lvRecipeConfVsNineSuccessMean{} & \ci{0.0}{\lvRecipeConfVsNineSuccessHi}$^*$ & \lvRecipeConfVsNineRouteReplayMean{} & \lvENineVsNineSZeroSuccessShare{} \\
\rL & 3 & \lvRecipeConfVbSevenpSuccessMean{} & \ci{\lvRecipeConfVbSevenpSuccessLo}{\lvRecipeConfVbSevenpSuccessHi} & \lvRecipeConfVbSevenpRouteReplayMean{} & \lvENineVbSevenpSZeroSuccessShare{} \\
\rowcolor{oursrow}\rLM (ours) & 5 & \textbf{\lvRecipeConfVbNineSuccessMean} & \ci{\lvRecipeConfVbNineSuccessLo}{\lvRecipeConfVbNineSuccessHi} & \textbf{\lvRecipeConfVbNineRouteReplayMean} & \lvENineVbNineSZeroSuccessShare{} \\
\midrule
\multicolumn{6}{@{}l@{}}{\emph{Visual-frame and mirroring ablations on \rLM (\cref{sec:frame})}} \\
no mirroring & 3 & \lvRecipeConfVbNinenmSuccessMean{} & \ci{\lvRecipeConfVbNinenmSuccessLo}{\lvRecipeConfVbNinenmSuccessHi} & \lvRecipeConfVbNinenmRouteReplayMean{} & -- \\
1.6\,m crop$^\dagger$ & 2 & \lvRecipeConfVfNinecSuccessMean{} & \ci{\lvRecipeConfVfNinecSuccessLo}{100}$^*$ & \lvRecipeConfVfNinecRouteReplayMean{} & -- \\
full scene$^\dagger$ & 3 & \lvRecipeConfVfNineSuccessMean{} & \ci{\lvRecipeConfVfNineSuccessLo}{\lvRecipeConfVfNineSuccessHi} & \lvRecipeConfVfNineRouteReplayMean{} & \lvENineVfNineSZeroSuccessShare{} \\
\bottomrule
\end{tabular*}
\caption{\textbf{SimVLA recipes on the 400-episode position swap.}
Swap success reports seed means and 95\% $t$ intervals ($^*$clipped to $[0, 100]$), route replay gives the seed-mean share of episodes failing at the target's training spot, and in domain evaluates seed~0 on 200 original LIBERO-Object episodes.
$^\dagger$Trained without mirroring, matched against the ``no mirroring'' reference row (\lvRecipeConfVbNinenmSuccessMean\%).}
\label{tab:recipes}
\end{table}

\begin{figure*}[t]
\centering
\includegraphics[width=\linewidth]{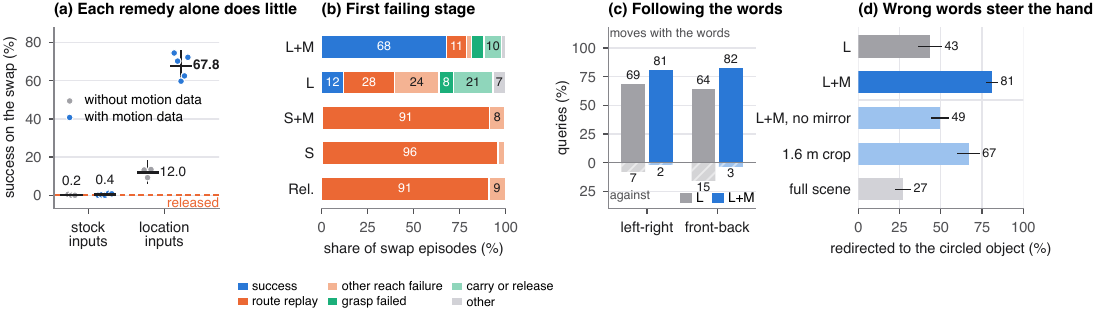}
\caption{\textbf{Factorial and diagnostic analysis on the LIBERO-Object swap (SimVLA).}
(a)~Swap success per training seed (dots, 400 episodes each), recipe mean (bars), 95\% $t$ interval (vertical lines), and released baseline (dashed).
(b)~First failing stage across pooled seeds (numbers mark shares $\ge 7\%$).
(c)~Share of approach queries followed by $\ge 5$\,mm of motion with (up) or against (down) a named direction.
(d)~Wrong-word test: share of scored episodes in which the policy lifts a circled distractor first, with 95\% Wilson intervals (bottom three rows without mirroring).
Motion data make location inputs actionable by converting stalled approaches into word-directed reaches.}
\label{fig:analysis}
\end{figure*}

\subsection{Main Results on the Position Swap}
\label{sec:alone}

Under stock inputs, continued fine-tuning (\rS) solves \lvRecipeConfVsZeroSuccessMean\% of swap episodes, and adding \lxMotionRecordedMinInt{} minutes of motion data (\rSM) reaches \lvRecipeConfVsNineSuccessMean\% (\cref{fig:analysis}a, \cref{tab:recipes}).
Location inputs alone fall short too.
Supplying grounded location words and the moving crop on the demonstrations alone (\rL) raises swap success only to \lvRecipeConfVbSevenpSuccessMean\%, even though \rL receives the exact same first-frame operator mark as our full recipe.
Combining both remedies (\rLM) lifts swap success to \lvRecipeConfVbNineSuccessMean\% across five seeds (\lvConfVbNineSTwoSuccessShare\%--\lvConfVbNineSZeroSuccessShare\%), reaches \lvRecipeConfVbNineOffspotMean\% on the seven off-spot targets, and improves all \lxRobustPosTasks{} tasks ($p = \lxRobustSignP$, sign test, \cref{fig:pertarget}, \supptab{tab:pertask}).

\Cref{tab:tests} quantifies this synergy.
Paired with location inputs, grasp-free motion adds +\lxHThreeEstimateAbs\pp{} (\rLM minus \rL), compared with +\lxHFourEstimateAbs\pp{} under stock inputs (\rSM minus \rS), giving a 2$\times$2 interaction of \lvHFiveEstimate\pp{}.
Free-space trajectories do nothing while the visual-state shortcut stays open, because static table pixels and global state still let the policy identify its habitual route from frame~0.
Conversely, blocking global coordinates without adding workspace motion leaves the policy with direction tokens toward regions of the table its action head has never traversed during training, whereas combining both remedies resolves nearly seven in ten swap episodes and leaves \lxCThreeFrontOfAllReachPct\% of SimVLA's remaining reach failures on four targets displaced straight toward the scene camera (\cref{sec:costs}).

\begin{table}[t]
\centering
\footnotesize
\setlength{\tabcolsep}{0pt}
\begin{tabular*}{\columnwidth}{@{\extracolsep{\fill}}lrc@{}}
\toprule
Controlled contrast (SimVLA) & Diff.\ (pp) & 95\% CI \\
\midrule
Full recipe vs.\ released (\rLM $-$ \rel) & \lvHOneEstimate & \ci{\lvHOneLo}{\lvHOneHi} \\
Full recipe vs.\ stock fine-tune (\rLM $-$ \rS) & \lvHTwoEstimate & \ci{\lvHTwoLo}{\lvHTwoHi} \\
Motion gain with location inputs (\rLM $-$ \rL) & \lvHThreeEstimate & \ci{\lvHThreeLo}{\lvHThreeHi} \\
Motion gain with stock inputs (\rSM $-$ \rS) & \lvHFourEstimate & \ci{\lvHFourLo}{\lvHFourHi} \\
\rowcolor{oursrow}2$\times$2 synergy: (\rLM $-$ \rL) $-$ (\rSM $-$ \rS) & \textbf{\lvHFiveEstimate} & \ci{\lvHFiveLo}{\lvHFiveHi} \\
\midrule
\multicolumn{3}{@{}l@{}}{\emph{Moving-crop width contrasts (no mirroring, \cref{sec:frame})}} \\
Swap success (30\,cm $-$ 1.6\,m) & \lvHSevenEstimate & \ci{\lvHSevenLo}{\lvHSevenHi} \\
Wrong-word redirect (30\,cm $-$ 1.6\,m) & \lvHSixEstimate & \ci{\lvHSixLo}{\lvHSixHi} \\
\bottomrule
\end{tabular*}
\caption{\textbf{Controlled factorial and crop-width contrasts on the 400-episode swap.}
Top: 2$\times$2 factorial contrasts isolating the synergistic interaction between location inputs and grasp-free motion.
Bottom: tight (30\,cm) versus workspace-wide (1.6\,m) gripper-centered crops.}
\label{tab:tests}
\end{table}

\subsection{Failure Stages and Counterfactual Steering}
\label{sec:divide}
\label{sec:words_steer}

Across stock runs, over nine in ten swap episodes end at the target's demonstration spot (\lvRecipeConfORouteReplayMean\% for \rel, \lvRecipeConfVsZeroRouteReplayMean\% for \rS, and \lvRecipeConfVsNineRouteReplayMean\% for \rSM, \cref{fig:analysis}b, \supptab{tab:stages}).
Motion data change nothing there.
Switching to location inputs (\rL) cuts route replay to \lvRecipeConfVbSevenpRouteReplayMean\% and keeps the arm away from the old spot, yet \lvRecipeConfVbSevenpStoppedBetweenMean\% of episodes stall between the training spot and the displaced target, another tenth drift elsewhere, and roughly one in five fails during the carry or basket release.
Adding grasp-free motion (\rLM) eliminates almost all mid-reach stalls and roughly halves carry-and-release failures so total reach failures drop to about one episode in seven.

Among approach queries followed by at least 5\,mm of hand motion (\cref{fig:analysis}c, \supptab{tab:words}), steps matching the named axis rise from \lxWfVbSevenpLrWith\% (\rL) to \lxWfVbNineLrWith\% (\rLM) along left-right and from \lxWfVbSevenpFbWith\% to \lxWfVbNineFbWith\% along front-back.
Opposing moves drop as well.
Steps against front-back words fall from \lxWfVbSevenpFbAgainst\% on \rL to \lxWfVbNineFbAgainst\% on \rLM (``front'' also matches the initial departure from the start pose).

To test whether $w_t$ causally steers the hand, we supply counterfactual target positions on 200 swap episodes per checkpoint (190 scored after excluding 10 SAM~2 failures on one task, \suppsec{sec:disclosure}).
The operator circles a distractor.
An episode counts as redirected when the policy lifts that circled distractor first, and under false words \rLM lifts the circled distractor first in \lvWhVbNineRedirectShare\% of scored episodes (\cref{fig:analysis}d) as true-target success drops to \lvWhVbNineTrueSuccessShare\%, redirecting at higher rates on lateral shifts than on front-back shifts (\lvWhVbNineRedirectLrShare\% vs.\ \lvWhVbNineRedirectFbShare\%).

\subsection{Visual Frame and Input Ablations}
\label{sec:frame}
\label{sec:views}

A 30\,cm crop changes two things at once: it hides distant table landmarks and it anchors the visual coordinate frame to the moving hand.
To separate table occlusion from ego-centric framing, we compare the tight $w = 30$\,cm crop against a wide $w = 1.6$\,m gripper-centered crop that translates with the hand while keeping the entire workspace visible in every training frame, and against the static full-scene camera (all without mirroring).

Keeping the full table in view does not weaken control.
Counterfactual wrong words redirect the 1.6\,m crop in \lvWhVfNinecRedirectShare\% of episodes versus \lvWhVbNinenmRedirectShare\% for the 30\,cm crop (\cref{tab:tests}), and their swap success rates are close across two versus three seeds (\lvRecipeConfVfNinecSuccessMean\% vs.\ \lvRecipeConfVbNinenmSuccessMean\%).
Replacing the moving crop with the static full-scene camera instead drops swap success to \lvRecipeConfVfNineSuccessMean\% (\lxVbNinenmMinusVfNineAbs\pp{} below the matched 30\,cm crop, 95\% CI \ci{\lxVbNinenmMinusVfNineLo}{\lxVbNinenmMinusVfNineHi}) as route replay rebounds to \lvRecipeConfVfNineRouteReplayMean\%.
Hiding the table is unnecessary.
Both cropped views share a coordinate frame moving with the gripper that the static camera lacks, although crop width also alters pixel scale.
Enabling left-right mirroring on the 30\,cm crop lifts swap success from \lvRecipeConfVbNinenmSuccessMean\% to \lvRecipeConfVbNineSuccessMean\% and wrong-word redirection from \lvWhVbNinenmRedirectShare\% to \lvWhVbNineRedirectShare\%.

\begin{figure*}[t]
\centering
\includegraphics[width=\linewidth]{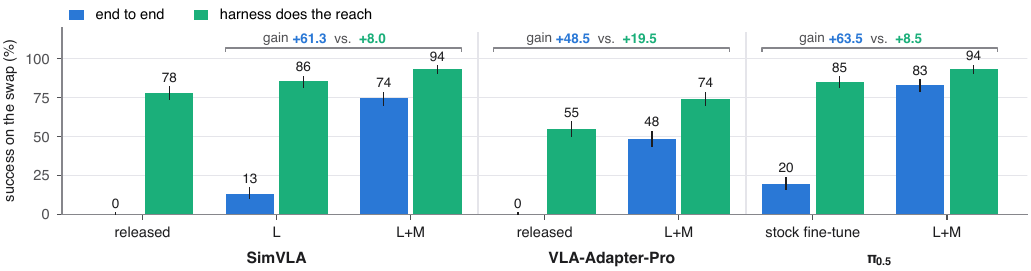}
\caption{\textbf{Reach-harness localization and cross-VLA transfer on the 400 swap episodes.}
Swap success end to end (blue) versus inside a planner harness that brings the gripper within 6\,cm of the grounded target and leaves the grasp to the policy (green), evaluated on seed~0 of each recipe with 95\% Wilson intervals.
Top brackets report paired gains end to end versus in the harness for motion data (\rL to \rLM) on SimVLA and the full recipe on VLA-Adapter-Pro and $\pi_{0.5}$.
Unmodified baselines already solve \lxVaOHarnessShare\%--\lxPlSZeroHarnessShare\% once brought near the target, placing the shortcut mainly in the reach, while \rLM also raises in-harness grasp success across all three VLAs (to \lxVbNineHarnessShare\%, \lxVaBNineHarnessShare\%, and \lxPlBNineHarnessShare\%).}
\label{fig:harness}
\end{figure*}

\subsection{Reach Localization and Cross-VLA Transfer}
\label{sec:va}
\label{sec:reach}

Why do grasp-free trajectories unlock manipulation at unseen spots without demonstrating a single grasp?
Evaluating seed~0 of each recipe inside the reach harness of~\cite{anonharness}, where a motion planner brings the gripper within 6\,cm of the grounded target before handing over control for the grasp and carrying the lifted item to the basket (\cref{fig:harness}), raises the untouched released SimVLA from \lvRecipeConfOSuccessMean\% end to end to \lxOHarnessShare\%.
Its grasping skill stayed intact.
Single-spot demonstrations corrupt where the arm travels across the table while preserving local wrist-guided grasping once the hand arrives near an object, which explains why contact-free trajectories containing zero grasps suffice to unlock end-to-end manipulation: motion data (\rL to \rLM) add +\lxXhTwoEtoeDiffAbs\pp{} end to end versus +\lxXhOneDiffAbs\pp{} in the harness (difference of gains +\lxXhTwoEstimateAbs\pp, 95\% CI \ci{\lxXhTwoLo}{\lxXhTwoHi}).
At the same time, our recipe substantially improves local grasp completion inside the 6\,cm harness itself as SimVLA rises from \lxOHarnessShare\% (\rel) to \lxVbSevenpHarnessShare\% with \rL (+\lxXhThreeDiffAbs\pp, 95\% CI \ci{\lxXhThreeLo}{\lxXhThreeHi}) and \lxVbNineHarnessShare\% with \rLM (+\lxXhOneDiffAbs\pp{} further, \ci{\lxXhOneLo}{\lxXhOneHi}) by keeping the hand centered on the displaced target during final grasp closure.

Two additional VLA architectures show both effects when trained with \rLM for 11{,}430 steps at batch size 32 on one seed (\cref{fig:harness}).
VLA-Adapter-Pro~\cite{vlaadapter}\footnote{Enhanced Pro version released by the authors of~\cite{vlaadapter} on 2025-09-22 (GitHub \texttt{OpenHelix-Team/\allowbreak VLA-Adapter}), evaluated and fine-tuned from Hugging Face \texttt{VLA-Adapter/\allowbreak LIBERO-Object-Pro}.} solves \lxVaOConfShare\% (0/400) of swap episodes from its released checkpoint while closing and rising on a distractor at the memorized spot in \lxVaOConfSwitched{} trials (\lxVaOConfSwitchedShare\%), whereas \rLM lifts end-to-end swap success to \lxVaBNineConfShare\% (95\% CI \ci{\lxVaBNineConfLo}{\lxVaBNineConfHi}, +\lxVaHOneDiffAbs\pp) and raises in-harness grasp success by +\lxXhFourDiffAbs\pp{} from \lxVaOHarnessShare\% to \lxVaBNineHarnessShare\% (95\% CI \ci{\lxXhFourLo}{\lxXhFourHi}).
For $\pi_{0.5}$~\cite{pi05}, matched LoRA~\cite{lora} fine-tunes across both transformer towers and the vision encoder ($\pi_{0.5}$ reads no robot state here) jump end to end from \lxPlSZeroConfK{}/\lxPlSZeroConfN{} swap episodes under stock inputs (\lxPlSZeroConfShare\%, scoring zero on \lxPlSZeroConfTasksZero{} of ten tasks) to \lxPlBNineConfK{} episodes with \rLM (\lxPlBNineConfShare\%, 95\% CI \ci{\lxPlBNineConfLo}{\lxPlBNineConfHi}, +\lxHpOneDiffAbs\pp) across all \lxPlBNineConfTasksSolved{} tasks.
Inside the harness, $\pi_{0.5}$ likewise rises by +\lxHlOneDiffAbs\pp{} from \lxPlSZeroHarnessShare\% to \lxPlBNineHarnessShare\% (95\% CI \ci{\lxHlOneLo}{\lxHlOneHi}, end-to-end minus harness gain +\lxHlTwoEstimateAbs\pp, \ci{\lxHlTwoLo}{\lxHlTwoHi}).
Neither transfer ran \rL alone, so these single-seed runs evaluate the combined recipe as a whole.

\subsection{Real-Robot Evaluation}
\label{sec:real}

\begin{figure}[!b]
\centering
\includegraphics[width=\linewidth]{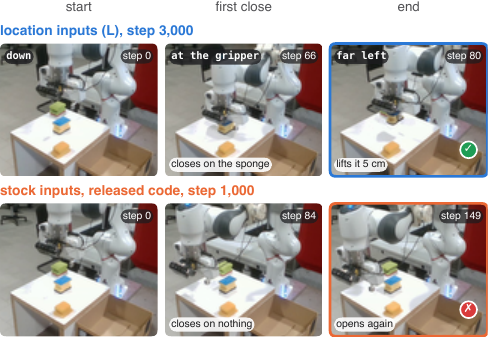}
\caption{\textbf{Matched physical rollouts on a Franka Panda.}
Starting from the same hover pose over identical sponge placements (location inputs at step~\lxRealLocHarnessStep{}, stock baseline at step~\lxRealOffHarnessStep{}), SimVLA with location inputs (\rL, top) follows the direction words to grasp and lift the blue-topped sponge, whereas the stock baseline (bottom) closes on empty space and reopens.}
\label{fig:real}
\end{figure}

We next test whether our gripper-anchored crop, calibrated depth boxes, and direction words guide a physical Franka Panda picking a blue-topped yellow sponge among two distractors (\cref{fig:real}, protocol in \suppsec{sec:realsetup}).
From 20 teleoperated demonstrations spanning roughly 17 grasp positions, we trained SimVLA with location inputs (\rL, evaluated at step~\lxRealLocHarnessStep{}) and SimVLA's unchanged released training code (served at step~\lxRealOffHarnessStep{}, while its backbone remains frozen under SimVLA's default schedule) without motion data, scoring a trial as successful when the policy picks the target sponge and lifts it by at least 3\,cm (every test placement lies within \lxRealPlaceDistMax\,cm of a trained grasp to isolate physical sensor-to-grasp execution).
Starting \lxRealHarnessHeightMin--\lxRealHarnessHeightMax\,cm above the sponge, location inputs succeed in \lxRealLocHarnessK{} of \lxRealLocHarnessN{} trials (\lxRealLocHarnessShare\%, 95\% CI \ci{\lxRealLocHarnessLo}{\lxRealLocHarnessHi}), whereas the stock baseline at step~\lxRealOffHarnessStep{} succeeds in \lxRealOffHarnessK{} of \lxRealOffHarnessN{} (\ci{\lxRealOffHarnessLo}{\lxRealOffHarnessHi}, \supptab{tab:real}), mirroring the near-target grasp gain seen inside the simulated harness (\cref{sec:va}) as the stock policy closes on empty air and reopens (\cref{fig:real}, bottom).
End-to-end rollouts show a smaller separation.
Starting from the home pose, location inputs succeed in \lxRealLocEtoeK{} of \lxRealLocEtoeN{} trials (\lxRealLocEtoeShare\%, 95\% CI \ci{\lxRealLocEtoeLo}{\lxRealLocEtoeHi}), whereas the stock baseline succeeds in \lxRealOffEtoeK{} of \lxRealOffEtoeN{} (\ci{\lxRealOffEtoeLo}{\lxRealOffEtoeHi}).
Because the two arms ran at different training steps and near trained grasp spots, this physical check demonstrates real-robot sensor-to-grasp execution rather than a step-matched swap comparison (\suppsec{sec:realsetup}).

\begin{figure*}[t]
\centering
\includegraphics[width=0.88\linewidth]{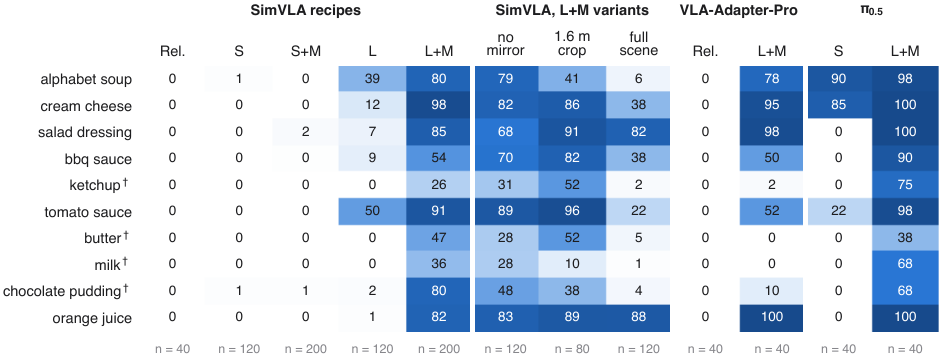}
\caption{\textbf{Swap success per target (\%).}
SimVLA: \rel (released), \rS, \rSM, \rL, and \rLM as in \cref{tab:recipes} with seeds pooled, alongside the three visual-frame variants of \rLM.
VLA-Adapter-Pro: released and \rLM (seed~0).
$\pi_{0.5}$: stock fine-tune (\rS) and \rLM fine-tune (seed~0), with $n$ episodes per target.
\rLM improves every target over \rL, and remaining errors concentrate on the four front-displaced items ($^\dagger$).}
\label{fig:pertarget}
\end{figure*}

\subsection{In-Domain Retention and Boundary Analysis}
\label{sec:costs}

On the 200-episode original LIBERO-Object suite, $\pi_{0.5}$ with \rLM solves \lxPlBNineIndomainShare\% versus \lxPlSZeroIndomainShare\% for the stock fine-tune, a paired difference of \lxHpTwoDiff\pp{} (95\% CI \ci{\lxHpTwoLo}{\lxHpTwoHi}).
Smaller backbones hold up too.
SimVLA retains \lvENineVbNineSZeroSuccessShare\% versus \lvENineOSuccessShare\% released (paired loss \lxSOneOMinusVbNineAbs\pp, \ci{\lvSOneLo}{\lvSOneHi}), and VLA-Adapter-Pro retains \lxVaBNineIndomainShare\% versus \lxVaOIndomainShare\%.

Breaking swap results down by target (\cref{fig:pertarget}, \supptab{tab:pertask}) separates six laterally or diagonally displaced items, where SimVLA with \rLM reaches the object in \lxCThreeOtherReachSuccShare\% of episodes (\lxCThreeOtherReachSuccK{}/\lxCThreeOtherReachSuccN{}) and $\pi_{0.5}$ solves \lxPlBNineConfOtherShare\% (\lxPlBNineConfOtherK{}/\lxPlBNineConfOtherN{}) end to end, from four items standing straight toward the scene camera.
Those four front-displaced targets (ketchup, butter, milk, and chocolate pudding) account for \lxCThreeFrontOfAllReachPct\% of SimVLA's reach failures (\lxCThreeFrontReachK{} of \lxCThreeAllReachK{}, or \lxCThreeFrontReachK{}/\lxCThreeFrontReachN{} episodes, task-group permutation $p = \lxCThreePermP$), where $\pi_{0.5}$ solves \lxPlBNineConfFrontK{}/\lxPlBNineConfFrontN{} and VLA-Adapter-Pro \lxVaBNineConfFrontK{}/\lxVaBNineConfFrontN{}, consistent with the weaker front-back redirection in \cref{sec:divide}.

Eight bimanual tasks on RoboTwin~2.0 (\suppsec{sec:robotwin}, \supptab{tab:robotwin}) test what happens when grasping itself depends on global pose: stock SimVLA and $\pi_{0.5}$ drop from \lxRtSvSEtoeInShare\% and \lxRtPlSEtoeInShare\% in domain to \lxRtSvSEtoeSwapShare\% on swapped scenes.
Grasping there depends on pose.
Even when a planner moves the arm to a demonstration's pre-grasp pose and carries the grasped object to release, swapped success remains far below in-domain (\lxRtSvSTposeSwapShare\% vs.\ \lxRtSvSTposeInShare\% for stock SimVLA, and \lxRtPlBTposeSwapShare\% vs.\ \lxRtPlBTposeInShare\% for $\pi_{0.5}$ with \rLM).
Free-space motion alone cannot repair policies whose demonstrations lock grasps and releases to fixed coordinates.

\section{Conclusion}
\label{sec:conclusion}
\label{sec:limits}

Three limitations bound our findings.
First, off-the-shelf open-vocabulary detectors missed cluttered swap targets (\cref{sec:inputs}), so our location inputs rely on a first-frame operator mark segmented by SAM~2, which \rL, \rLM, and the crop variants share equally while \rel receives no mark.
Second, swap evaluation covers ten fixed layouts across 3--5 SimVLA seeds and single-seed transfers on VLA-Adapter-Pro and $\pi_{0.5}$.
Third, remaining reach errors concentrate on targets displaced toward the scene camera (\cref{sec:costs}), while scripted motion collection reads simulator poses during data generation (avoiding contact for physical feasibility), repairs reaching without fixing pose-locked grasps on RoboTwin~2.0 (\suppsec{sec:robotwin}), and leaves per-channel ablations inside \rL and unseen-spot physical swaps to future work.

Fine-tuned VLAs clear LIBERO-Object largely by memorizing where each named item starts and replaying that trajectory onto distractors when positions swap.
Neither remedy works alone.
Combining relative direction words in a moving gripper frame (\lvRecipeConfVbSevenpSuccessMean\% alone) with \lxMotionRecordedMinInt{} minutes of scripted, grasp-free motion (\lvRecipeConfVsNineSuccessMean\% alone) reaches \lvRecipeConfVbNineSuccessMean\% swap success on SimVLA, lifts VLA-Adapter-Pro to \lxVaBNineConfShare\% and $\pi_{0.5}$ to \lxPlBNineConfShare\%, and raises near-target grasp rates inside the reach harness across all three VLAs without new human grasps.
Replacing the first-frame mark with reliable 3D open-vocabulary grounding and resolving reach failures on targets standing directly toward the camera remain the two main steps next.

{
    \small
    \bibliographystyle{ieeenat_fullname}
    \bibliography{refs}
}

\clearpage
\setcounter{dbltopnumber}{2}
\appendix
\twocolumn[
  \centering
  \Large
  \textbf{\thetitle}\\
  \vspace{0.5em}Appendix \\
  \vspace{1.0em}
]

\begin{strip}
\centering
\captionsetup{hypcap=false}
{\footnotesize
\setlength{\tabcolsep}{4.8pt}
% generated by scripts/paper_numbers.py from results/per_task.csv, data/va/va_conf_1/rows.csv and data/pi05/libero/; do not edit
\begin{tabular}{lrrrrrrrrrrrr}
\toprule
Target & Rel. & S & S+M & L & L+M & no mir. & 1.6 m & full & VA Rel. & VA L+M & $\pi_{0.5}$ S & $\pi_{0.5}$ L+M \\
\midrule
alphabet soup & 0 & 1 & 0 & 39 & 80 & 79 & 41 & 6 & 0 & 78 & 90 & 98 \\
cream cheese & 0 & 0 & 0 & 12 & 98 & 82 & 86 & 38 & 0 & 95 & 85 & 100 \\
salad dressing & 0 & 0 & 2 & 7 & 85 & 68 & 91 & 82 & 0 & 98 & 0 & 100 \\
bbq sauce & 0 & 0 & 0 & 9 & 54 & 70 & 82 & 38 & 0 & 50 & 0 & 90 \\
ketchup$^\dagger$ & 0 & 0 & 0 & 0 & 26 & 31 & 52 & 2 & 0 & 2 & 0 & 75 \\
tomato sauce & 0 & 0 & 0 & 50 & 91 & 89 & 96 & 22 & 0 & 52 & 22 & 98 \\
butter$^\dagger$ & 0 & 0 & 0 & 0 & 47 & 28 & 52 & 5 & 0 & 0 & 0 & 38 \\
milk$^\dagger$ & 0 & 0 & 0 & 0 & 36 & 28 & 10 & 1 & 0 & 0 & 0 & 68 \\
chocolate pudding$^\dagger$ & 0 & 1 & 1 & 2 & 80 & 48 & 38 & 4 & 0 & 10 & 0 & 68 \\
orange juice & 0 & 0 & 0 & 1 & 82 & 83 & 89 & 88 & 0 & 100 & 0 & 100 \\
\midrule
Episodes per target & 40 & 120 & 200 & 120 & 200 & 120 & 80 & 120 & 40 & 40 & 40 & 40 \\
\bottomrule
\end{tabular}
 
}
\captionof{table}{\textbf{Swap success rate per target (\%)} corresponding to \cref{fig:pertarget}. Daggers ($^\dagger$) mark the four front-displaced targets.}
\label{tab:pertask}

\vspace{1.0em}
{\footnotesize
\setlength{\tabcolsep}{6pt}
% generated by scripts/paper_numbers.py from results/word_following.csv and results/wrong_hint_axis.csv; do not edit
\begin{tabular}{@{}lrrrrrrr@{}}
\toprule
 & \multicolumn{2}{c}{Left-right} & \multicolumn{2}{c}{Front-back} & \multicolumn{3}{c}{Redirected by wrong words} \\
\cmidrule(lr){2-3}\cmidrule(lr){4-5}\cmidrule(l){6-8}
Recipe & with & against & with & against & left-right & front-back & all \\
\midrule
L & 68.9 & 7.4 & 64.3 & 15.3 & 55.2 {\scriptsize(48/87)} & 31.7 {\scriptsize(32/101)} & 43.2 {\scriptsize(82/190)} \\
L+M & 81.1 & 2.0 & 82.4 & 2.9 & 85.1 {\scriptsize(222/261)} & 77.6 {\scriptsize(235/303)} & 81.2 {\scriptsize(463/570)} \\
L+M, no mirroring & 73.4 & 3.3 & 78.6 & 3.3 & 77.0 {\scriptsize(134/174)} & 24.8 {\scriptsize(50/202)} & 49.5 {\scriptsize(188/380)} \\
1.6 m crop$^\dagger$ & 72.0 & 6.8 & 77.2 & 3.7 & 86.2 {\scriptsize(75/87)} & 49.5 {\scriptsize(50/101)} & 66.8 {\scriptsize(127/190)} \\
full scene$^\dagger$ & 52.8 & 12.0 & 57.9 & 12.6 & 44.3 {\scriptsize(77/174)} & 11.4 {\scriptsize(23/202)} & 26.8 {\scriptsize(102/380)} \\
\bottomrule
\end{tabular}
 
}
\captionof{table}{\textbf{Approach word following and counterfactual redirection per axis} (\%).
With / against: share of pooled approach queries followed by $\ge 5$\,mm of motion along or against a named axis.
Redirected: share of scored wrong-word episodes (counts in parentheses) in which the circled distractor is lifted first, split by primary counterfactual axis (``all'' includes diagonal cases).
$^\dagger$Without mirroring.}
\label{tab:words}
\captionsetup{hypcap=true}
\end{strip}

\section{Per-Target Swap Results}
\label{sec:pertask}

\Cref{tab:pertask} lists the numeric swap success rates per target plotted in \cref{fig:pertarget} across all SimVLA recipes (seeds pooled), VLA-Adapter-Pro, and $\pi_{0.5}$, with daggers marking the four targets standing straight in front of their training spots (\cref{sec:costs}).
Stock policies stay near zero.
Across all ten targets, \rLM improves swap success over \rL on SimVLA.

\section{Word Following and Wrong Words per Axis}
\label{sec:words}

\Cref{tab:words} reports stepwise approach alignment (\cref{fig:analysis}c) and counterfactual wrong-word redirection (\cref{fig:analysis}d) per workspace axis across all location-input recipes.
Lateral shifts redirect more episodes.
Every recipe lifts the circled distractor at higher rates under left-right wrong words than under front-back wrong words.

\section{Failure Stages in Detail}
\label{sec:stages}

Post-hoc traces compute every label.
\Cref{tab:stages} splits the first-failing-stage summary of \cref{fig:analysis}b into detailed sub-stages and adds the three single-factor variants of \rLM, where route replay and other reach failures follow \cref{sec:setup}, grasp failures reach the target without lifting it, carry failures drop the object or miss the basket, and release failures never open at the basket or drop outside it.

\begin{table*}[!t]
\centering
\footnotesize
\setlength{\tabcolsep}{5.2pt}
% generated by scripts/paper_numbers.py from results/taxonomy.csv; do not edit
\begin{tabular}{@{}llrrrrrrrr@{}}
\toprule
 & First failing stage & Rel. & S & S+M & L & L+M & no mir. & 1.6 m & full \\
\midrule
 & success & 0.0 & 0.2 & 0.4 & 12.0 & 67.8 & 60.7 & 63.9 & 28.6 \\
\addlinespace[2pt]
reach & route replay to the training spot & 90.8 & 95.7 & 90.8 & 27.5 & 10.8 & 8.8 & 9.5 & 30.5 \\
 & stopped between spot and target & 0.0 & 0.0 & 0.1 & 13.8 & 1.4 & 2.5 & 4.4 & 10.2 \\
 & went elsewhere & 8.8 & 3.5 & 7.1 & 10.5 & 1.1 & 1.9 & 2.8 & 9.3 \\
 & never went down & 0.2 & 0.2 & 1.2 & 0.1 & 0.1 & 0.0 & 0.0 & 2.2 \\
\addlinespace[2pt]
grasp & grasp failed at the target & 0.0 & 0.0 & 0.1 & 7.8 & 7.0 & 14.4 & 11.9 & 6.5 \\
\addlinespace[2pt]
carry & dropped while carrying & 0.0 & 0.0 & 0.0 & 0.5 & 0.0 & 0.2 & 0.0 & 0.0 \\
 & never reached the basket & 0.0 & 0.0 & 0.0 & 0.8 & 0.1 & 0.2 & 0.0 & 0.1 \\
\addlinespace[2pt]
release & at the basket, never released & 0.0 & 0.0 & 0.0 & 0.8 & 0.3 & 0.4 & 0.1 & 0.2 \\
 & released over the basket, failed & 0.0 & 0.0 & 0.0 & 2.4 & 5.9 & 3.7 & 3.2 & 3.2 \\
 & released outside the basket & 0.0 & 0.0 & 0.0 & 16.8 & 3.1 & 4.2 & 0.9 & 2.7 \\
\addlinespace[2pt]
other & out of time & 0.0 & 0.2 & 0.1 & 6.8 & 2.0 & 2.8 & 3.1 & 6.3 \\
 & grounding failed & 0.0 & 0.0 & 0.0 & 0.2 & 0.2 & 0.2 & 0.2 & 0.2 \\
 & grounding failed (analysis) & 0.2 & 0.2 & 0.2 & 0.0 & 0.0 & 0.0 & 0.0 & 0.0 \\
\midrule
 & Episodes & 400 & 1200 & 2000 & 1200 & 2000 & 1200 & 800 & 1200 \\
\bottomrule
\end{tabular}
 
\caption{\textbf{First failing stage on the swap} (\% of episodes, seeds pooled).
Recipes match \cref{tab:recipes}, while ``no mir.'', ``1.6\,m'', and ``full'' denote the three single-factor variants of \rLM.
Grounding failed (analysis): stock recipes receive no operator mark, so post-hoc scoring runs frame-0 grounding independently.}
\label{tab:stages}
\end{table*}

\begin{figure*}[!t]
\centering
\includegraphics[width=\linewidth]{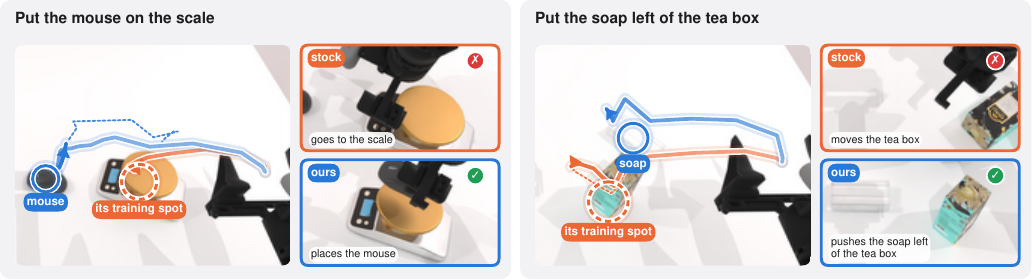}
\caption{\textbf{The \lxRtSvBEtoeSwapK{} swapped RoboTwin~2.0 scenes (of \lxRtSvBEtoeSwapN) solved end to end by SimVLA with \rLM.}
Trajectories (solid reach, dotted carry) are drawn on re-rendered start frames with the displaced target (blue ring) and its training spot (dashed orange ring).
Stock SimVLA (orange) drives to the distractor on the training spot, whereas \rLM (blue) places the mouse on the scale and pushes the soap left of the tea box.}
\label{fig:gallery}
\end{figure*}

\section{Additional Simulator: RoboTwin~2.0}
\label{sec:robotwin}

We also evaluated SimVLA and $\pi_{0.5}$ on eight bimanual pick-and-place tasks of RoboTwin~2.0~\cite{robotwin2}, where a scripted expert records 50 demonstrations per task with each object at a fixed spot and the swap trades the grasped object with its placement target (\cref{tab:robotwin}), testing one training seed per arm (without mirroring) across 200 in-domain and 200 swapped scenes after excluding expert-dropped scenes.

Stock policies fail every swap.
SimVLA solves \lxRtSvSEtoeInShare\% in domain versus \lxRtSvSEtoeSwapShare\% (0/\lxRtSvSEtoeSwapN) swapped, and $\pi_{0.5}$ solves \lxRtPlSEtoeInShare\% in domain versus \lxRtPlSEtoeSwapShare\% (0/\lxRtPlSEtoeSwapN) swapped.
End to end with \rLM, SimVLA solves \lxRtSvBEtoeSwapShare\% (\lxRtSvBEtoeSwapK/\lxRtSvBEtoeSwapN, shown in \cref{fig:gallery}, in-domain \lxRtSvBEtoeInShare\%) and $\pi_{0.5}$ solves \lxRtPlBEtoeSwapShare\% (in-domain \lxRtPlBEtoeInShare\%).

In the trained-pose harness, a planner brings the gripper to a demonstration's pre-grasp pose above the camera-sensed target and, once closed, carries it to a demonstration's pre-release pose at a scripted sketch arrowhead.
Swapped success still stays far below in-domain: \lxRtSvBTposeSwapShare\% (\rLM) and \lxRtSvSTposeSwapShare\% (stock) for SimVLA, and \lxRtPlBTposeSwapShare\% (\rLM) and \lxRtPlSTposeSwapShare\% (stock) for $\pi_{0.5}$, against \lxRtSvBTposeInShare\%--\lxRtPlBTposeInShare\% in domain.
Even with the reach removed, RoboTwin policies fail during grasping and releasing because the bimanual demonstrations couple those actions to fixed workspace poses.
The two simulator harnesses differ in construction and are not compared numerically.

\begin{table*}[t]
\centering
\footnotesize
\begin{minipage}[t]{0.48\textwidth}\vspace{0pt}
\centering
\setlength{\tabcolsep}{4pt}
% generated by scripts/paper_numbers.py from data/simvla/robotwin/ and data/pi05/robotwin/; do not edit
\begin{tabular}{@{}llrr@{}}
\toprule
Policy and inputs & Start & In domain & Swapped \\
\midrule
SimVLA, stock & end to end & 62.0 {\scriptsize(124/200)} & 0.0 {\scriptsize(0/199)} \\
SimVLA, L+M, no mirr. & end to end & 34.2 {\scriptsize(68/199)} & 1.0 {\scriptsize(2/196)} \\
SimVLA, stock & trained pose & 61.8 {\scriptsize(123/199)} & 1.5 {\scriptsize(3/198)} \\
SimVLA, L+M, no mirr. & trained pose & 59.5 {\scriptsize(119/200)} & 10.1 {\scriptsize(20/198)} \\
\midrule
$\pi_{0.5}$, stock & end to end & 35.0 {\scriptsize(70/200)} & 0.0 {\scriptsize(0/199)} \\
$\pi_{0.5}$, L+M, no mirr. & end to end & 47.0 {\scriptsize(94/200)} & 6.6 {\scriptsize(13/197)} \\
$\pi_{0.5}$, stock & trained pose & 61.0 {\scriptsize(122/200)} & 5.5 {\scriptsize(11/199)} \\
$\pi_{0.5}$, L+M, no mirr. & trained pose & 77.4 {\scriptsize(154/199)} & 29.8 {\scriptsize(59/198)} \\
\bottomrule
\end{tabular}
 
\caption{\textbf{RoboTwin~2.0 success across eight tasks} (\%, counts in parentheses, one seed per arm).
End to end acts from the start pose, whereas in the trained pose a planner executes the reach and carry while the policy grasps and releases.}
\label{tab:robotwin}
\end{minipage}\hfill
\begin{minipage}[t]{0.48\textwidth}\vspace{0pt}
\centering
\setlength{\tabcolsep}{4pt}
% Verified real-robot table for arXiv (location inputs at step 3,000; stock baseline at step 1,000)
\begin{tabular}{@{}llcc@{}}
\toprule
SimVLA & Step & From above & End to end \\
\midrule
location inputs (\rL) & 3{,}000 & \textbf{8/20} {\scriptsize[21.9, 61.3]} & \textbf{3/20} {\scriptsize[5.2, 36.0]} \\
stock, released code & 1{,}000 & 0/20 {\scriptsize[0.0, 16.1]} & 0/20 {\scriptsize[0.0, 16.1]} \\
\bottomrule
\end{tabular}
 
\caption{\textbf{Real-robot evaluation: picks with $\ge 3$\,cm lift out of \lxRealLocHarnessN{} trials} (95\% intervals in \%, one seed per arm).
Location inputs served step~\lxRealLocHarnessStep{} while both stock runs served step~\lxRealOffHarnessStep{} (\cref{sec:realsetup}).}
\label{tab:real}
\end{minipage}
\end{table*}

\section{Real-Robot Protocol Details}
\label{sec:realsetup}

On a Franka Panda with front and wrist RealSense cameras (10\,Hz), teleoperation recorded 23 demonstrations of ``pick up the yellow sponge with blue top and put it in the box'' (20 training demonstrations across roughly 17 grasp spots and 3 held-out validation episodes, with a fixed box location and no motion data).
Both compared arms initialize from the released LIBERO SimVLA checkpoint (\cref{tab:real}).

Our location-input arm (\rL) adapts \cref{sec:inputs} to the physical cell in six ways.
Direction words use the unmirrored robot base frame for the angled front camera, front-camera extrinsics are fitted on the recorded demonstrations, and the gripper sits 0.45 crop widths below the top edge so crops remain inside the image.
Finger width in the robot state stays constant to prevent premature re-closing, and three open targets follow each release.
Carry words aim at the demonstration release point while an operator circles the target sponge once in frame~0.
The stock baseline runs SimVLA's unchanged released training code and settings on the 20 demonstrations in LIBERO's file layout, which freezes the backbone for the first 1{,}000 steps.

Three sponges populate every trial under the same instruction.
After each query, the robot executes only the first predicted action before replanning and allows orientation control.
Hover episodes start above the target sponge at four placements (1.3--2.9\,cm from the nearest trained grasp) with five gripper offsets per place (centered and shifted along $\pm x$ and $\pm y$, 150-step budget), reusing matched places and offsets across arms.
Location inputs pick the sponge at every place (\cref{tab:real_places}), reaching \lxRealLocHarnessK{}/\lxRealLocHarnessN{} (\lxRealLocHarnessShare\%, \cref{tab:real}) in a median of 86 steps (51--117), whereas stock picks at none (0/20).
End-to-end episodes start from the demonstrations' ready pose (17.7--17.8\,cm above the sponge, 0.8--\lxRealPlaceDistMax\,cm from the nearest trained grasp, 300-step budget) across 20 matched placements, where location inputs succeed in \lxRealLocEtoeK{}/\lxRealLocEtoeN{} (\lxRealLocEtoeShare\%, 159--263 steps) versus 0/20 for stock.
With 20 trials per arm, this small end-to-end difference remains noisy.
An operator scores success when the policy lifts the sponge by at least 3\,cm without scoring box placement.
Recorded failure notes show location inputs pushing the sponge away, pausing near grasp height without closing, or grasping without lifting, whereas stock closes early and moves toward the box.

\begin{table}[t]
\centering
\footnotesize
\setlength{\tabcolsep}{4.5pt}
\begin{tabular}{@{}lcccc@{}}
\toprule
Place & Sponge $x, y$ (cm) & Nearest grasp (cm) & Loc.\ (\rL) & Stock \\
\midrule
A & 47.1, 3.4 & 2.9 & \textbf{2/5} & 0/5 \\
B & 48.0, $-$7.1 & 1.5 & \textbf{3/5} & 0/5 \\
C & 47.4, 14.1 & 1.3 & \textbf{1/5} & 0/5 \\
D & 37.5, 3.9 & 2.6 & \textbf{2/5} & 0/5 \\
\midrule
All & -- & 1.3--2.9 & \textbf{8/20} & 0/20 \\
\bottomrule
\end{tabular}
\caption{\textbf{Physical hover picks per sponge place.}
Coordinates give the mean of the five depth groundings in the robot base frame (spread $\le 1.1$\,cm).
Each arm ran five gripper offsets per place (centered and $\pm x$, $\pm y$).}
\label{tab:real_places}
\end{table}

Three implementation and logging notes qualify the physical comparison.
First, both stock runs (hover and end to end) served checkpoint step~\lxRealOffHarnessStep{}, so the stock backbone remained frozen under SimVLA's default schedule and only its action encoder and decoder differed from initialization, whereas location inputs served step~\lxRealLocHarnessStep{} (a 5-episode check of location inputs at step 1{,}000 on place~A gave 2/5 picks, too few for a matched-step comparison).
Second, episodes 6--20 of the initial hover run for location inputs inadvertently used RGB-estimated depth (5/15 picks, 7/20 overall) and were repeated the next morning with RealSense depth (6/15 picks, giving the reported 8/20 over episodes 1--5 and 21--35 across start heights of \lxRealHarnessHeightMin--\lxRealHarnessHeightMax\,cm).
Third, a camera timeout ended episode 17 of the stock end-to-end run at step 138 of 300, scored as a failure without repetition.
Because the two arms ran at different steps (3{,}000 vs.\ 1{,}000), every test spot lies within \lxRealPlaceDistMax\,cm of a trained grasp, each arm uses one seed, scoring was unblinded, and places B--D ran in the evening for stock versus the next morning for depth repeats, this physical check shows only that location inputs can guide a real robot to a grasp rather than providing a step-matched comparison or unseen-spot swap test.

\section{First-Frame Grounding and State Isolation}
\label{sec:disclosure}

In simulation, the frame-0 operator mark (target circle and basket arrow, falling back to basket coordinates when occluded in frame~0) and the distractor choice in the wrong-word test read frame-0 simulator masks, while camera matrices provide calibrated extrinsics and intrinsics.
Zero simulator state leaks afterward.
Static and runtime code checks verified that no simulator object pose or scene state reaches any policy after frame~0, and in the wrong-word test SAM~2 fails to ground the third distractor on ten episodes of a single task per checkpoint for 190 scored episodes.

\end{document}